\documentclass[runningheads]{llncs}
\usepackage[T1]{fontenc}
\usepackage{graphicx}
\usepackage{booktabs}
\usepackage{amsmath}
\usepackage{url}
\usepackage{microtype}
\begin{document}
\title{Label-Efficient Few-Shot Adaptation of Foundation Models for OCT Classification}
\titlerunning{Label-Efficient Few-Shot Adaptation of Foundation Models}
% If the paper title is too long for the running head, you can set
% an abbreviated paper title here
%
\author{Anastasiia Rozhyna\inst{1,2,*}\orcidID{0009-0000-6912-2565} \and
Gábor Márk Somfai\inst{3,4}\orcidID{0000-0001-6329-442X} \and
Henning Müller\inst{1,2,5}\orcidID{0000-0001-6800-9878} \and Rui Santos\inst{3,4}\orcidID{0000-0001-6003-9079}}
\authorrunning{A. Rozhyna et al.}
% First names are abbreviated in the running head.
% If there are more than two authors, 'et al.' is used.
%
\institute{University of Applied Sciences Western Switzerland (HES-SO), Sierre, Switzerland\\
\and University of Geneva, Geneva, Switzerland\\
\email{*Corresponding author:anastasiia.rozhyna@hevs.ch}
\and Stadtspital Zürich, Department of Ophthalmology, Zurich, Switzerland 
\and Spross Research Institute, Zurich, Switzerland
\and The Sense Research and Innovation Center, Lausanne, Switzerland}
\maketitle              % typeset the header of the contribution
\begin{abstract}
Few-shot adaptation of pretrained vision encoders for optical coherence tomography (OCT) classification remains under-researched, particularly when only a few labeled scans are available per disease class. Retinal foundation models provide reusable ophthalmic representations, yet it remains unclear whether low-label OCT classification is better addressed by updating model parameters or by exploiting the geometry of frozen feature spaces. In this work, we evaluate frozen representations of three retinal-domain foundation models (RETFound, VisionFM, UrFound) and two general-purpose vision encoders (ImageNet ViT-B and DINOv2). We compare four adaptation strategies: a nearest-centroid prototype classifier, a linear probe, a k-nearest-neighbour classifier, and last-block fine-tuning. All methods are evaluated on two OCT datasets, OCTDL and OCTID, across few-shot regimes of $k$ $ \in {1, 2, 4, 8, 16, 32, 64} $ scans per class over ten few-shot episodes per configuration. Averaged across the five encoder and consistently for each of them a nearest-centroid prototype classifier on frozen features is the most label-efficient adaptation strategy on both datasets, with the strongest results obtained using UrFound. These results show that, for few-shot OCT classification, the geometry of frozen pretrained representations is more useful than additional parameter optimization, and that prototype classification provides an accurate, computationally efficient and label-efficient alternative to fine-tuning.

\end{abstract}
\section{Background}
OCT (Optical Coherence Tomography) is one of the main imaging tools in clinical ophthalmology~\cite{oct}. Automated B-scan classification can support the diagnosis for ocular diseases. However, deep learning systems usually need large labeled cohorts with expert annotations~\cite{data}. For less represented conditions in datasets, such as retinal artery occlusion a single clinical site may have only a small number of labeled scans.  Thus, in the real world it is likely that many OCT classification problems are few-shot problems and as such the model must be adapted with only a few dozen examples per class.
Retinal foundation models such as RETFound, VisionFM, and UrFound promise transferable OCT features~\cite{zhou2023foundation}, \cite{visionfm}, \cite{urfound}; however, the choice between the most efficient adaptation strategy with only a few labeled scans is still challenging between fine-tuning, a trained linear head and a prototype classifier.
Previous studies demonstrated that much of the strength of few-shot classifiers lies not in the classifier but in the geometry of the frozen feature space~\cite{simpleshot}, \cite{protonet}. 
Thus, a question remains: when labels are scarce, how should these models be adapted? The most common options are to fine-tune part of the backbone, train a linear probe on frozen features, or use a prototype classifier. Although prototypes are strong in learning a few shots of natural images~\cite{prototype}, their behavior against fine-tuning of the backbone in clinical OCT, under calibration and computing constraints, is not established. 
\section{Methods}
\begin{figure}[!ht]
\vspace{-21pt}
\includegraphics[width=\textwidth]{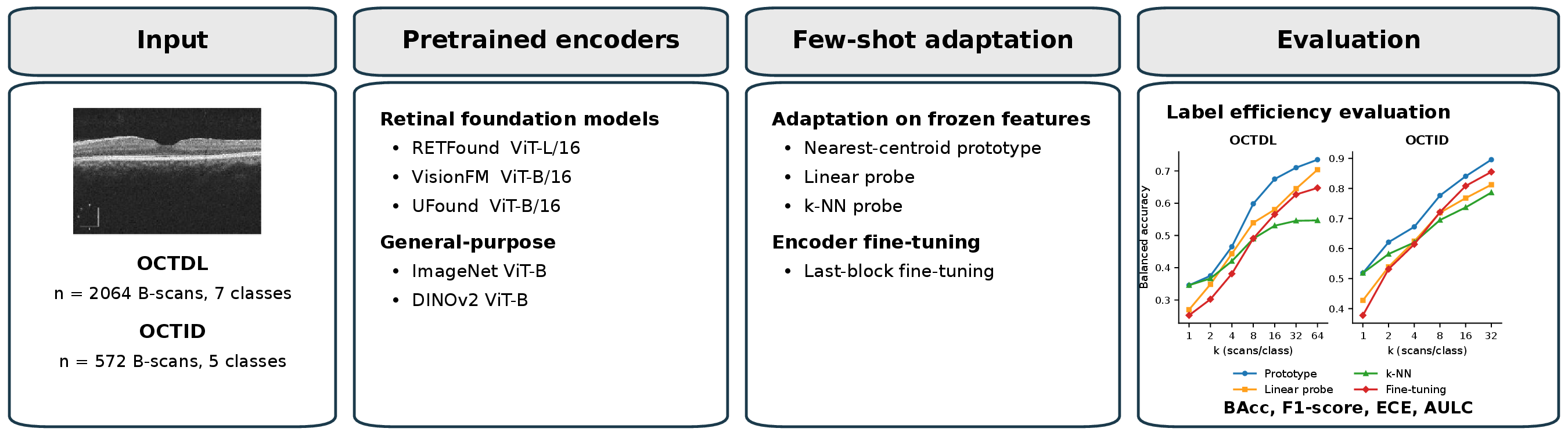}
\caption{Overview of the proposed label-efficient OCT classification workflow; pretrained encoders extract frozen features, performance is evaluated on the held-out test set.}
\label{fig1}
\end{figure}

We use two public OCT datasets that differ in device vendor, country, class count, and difficulty. OCTDL (2,064 fovea-centred B-scans, 821 patients, Optovue Avanti RTVue XR, Russia) composed of seven classes and  OCTID (572 fovea-centred B-scans, Cirrus HD-OCT,  India) composed of five classes~\cite{octdl}, \cite{octid}. OCTDL was divided into 70:15:15 splits and OCTID was used with previously predefined splits. For each dataset, we evaluated five pretrained ViT encoders: three retinal foundation models, RETFound, VisionFM, and UrFound, and two general-purpose controls, supervised ImageNet ViT-B and self-supervised DINOv2 ViT-B \cite{dinov2}. We compared four adaptation strategies; three operate on frozen features and one updates the encoder (see Fig.~\ref{fig1}).

We compared four adaptation strategies on the frozen features: a nearest-centroid prototype classifier~\cite{simpleshot}, \cite{few-shot}, a k-nearest-neighbor classifier and a linear probe, together with the last-block fine-tuning, in which the final transformer block and normalization layers are unfrozen and optimized with a new classification head. The first three operate entirely on frozen representations, whereas fine-tuning updates encoder parameters, testing whether deeper feature adaptation helps under severe label scarcity.
\section{Results and Conclusion}
The results demonstrate a performance gap between foundation models pretrained on domain-specific retinal images and those on general data. Across all evaluations on both datasets, retinal-specific models achieved superior discriminative performance.
\begin{table}[t]
\centering
\caption{Adaptation methods on OCTDL and OCTID, mean\,$\pm$\,std across the five
encoders. BAcc, macro-F1, and ECE are reported at the largest
budget ($k{=}64$ / $k{=}32$)}
\label{tab:metrics}
\setlength{\tabcolsep}{4pt}
\resizebox{\textwidth}{!}{%
\begin{tabular}{lcccc@{\hspace{1em}}cccc}
\toprule
& \multicolumn{4}{c}{\textbf{OCTDL}} & \multicolumn{4}{c}{\textbf{OCTID}}\\
\cmidrule(lr){2-5}\cmidrule(lr){6-9}
Method & BAcc & F1& ECE & AULC
       & BAcc & F1 & ECE & AULC\\
\midrule
Nearest-centroid prototype & \textbf{0.735\,$\pm$\,0.052} & \textbf{0.699\,$\pm$\,0.053} & \textbf{0.056\,$\pm$\,0.009} & \textbf{0.561\,$\pm$\,0.040} & \textbf{0.896\,$\pm$\,0.025} & \textbf{0.894\,$\pm$\,0.025} & \textbf{0.049\,$\pm$\,0.006} & \textbf{0.723\,$\pm$\,0.050} \\
Linear probe               & 0.704\,$\pm$\,0.036 & 0.592\,$\pm$\,0.037 & 0.086\,$\pm$\,0.014 & 0.507\,$\pm$\,0.045 & 0.812\,$\pm$\,0.021 & 0.806\,$\pm$\,0.022 & 0.087\,$\pm$\,0.017 & 0.654\,$\pm$\,0.042 \\
k-NN                       & 0.547\,$\pm$\,0.064 & 0.455\,$\pm$\,0.076 & 0.108\,$\pm$\,0.019 & 0.466\,$\pm$\,0.055 & 0.786\,$\pm$\,0.055 & 0.784\,$\pm$\,0.057 & 0.147\,$\pm$\,0.019 & 0.657\,$\pm$\,0.052 \\
Last-block FT              & 0.647\,$\pm$\,0.070 & 0.595\,$\pm$\,0.062 & 0.068\,$\pm$\,0.007 & 0.469\,$\pm$\,0.075 & 0.855\,$\pm$\,0.027 & 0.855\,$\pm$\,0.024 & 0.059\,$\pm$\,0.009 & 0.658\,$\pm$\,0.045 \\
\bottomrule
\end{tabular}}
\end{table}

Across both datasets and all five encoders, the nearest-centroid prototype was the strongest and most label-efficient adaptation, achieving the best BAcc, F1, ECE, and AULC. The prototype achieved the highest AULC for each encoder in both datasets, and its strongest configuration (UrFound) reached BAcc 0.802; it reached 90\% of its peak accuracy with about 16 labeled scans per class. 
% the following is a discussion and should be separated from the results
This likely reflects a bias–variance trade-off: low-variance prototypes generalise better than additional optimised parameters under severe label scarcity.
These results indicate that for few-shot OCT classification with foundation models the geometry of frozen representations is more useful than additional parameter optimization, and that a simple prototype classifier that does not need gradient-based training provides an accurate, computationally efficient, and label-efficient alternative to fine-tuning. Extension to other modalities remains a question for future work.
%
%
% ---- Bibliography ----
%
% BibTeX users should specify bibliography style 'splncs04'.
% References will then be sorted and formatted in the correct style.
%
% \bibliographystyle{splncs04}
% \bibliography{mybibliography}
%

\end{document}